\pdfoutput=1
\documentclass[11pt]{article}
\usepackage[preprint]{acl}

\usepackage{times}
\usepackage{latexsym}
\usepackage[T1]{fontenc}
\usepackage[utf8]{inputenc}
\usepackage{microtype}

\usepackage{graphicx}
\usepackage{booktabs}
\usepackage{amsmath}
\usepackage{xcolor}
\usepackage{pgfplots}
\pgfplotsset{compat=1.18}

\newcommand{\sys}{\textsc{Tastiera}}
\newcommand{\ex}[1]{\textit{#1}}

\title{\sys: A Hybrid Lexicon and Language-Model Approach to\\
Diacritic Restoration, Spelling Correction and\\
Word Prediction for Albanian}

\author{Eledi Dyrkaj \\
  E-Soft Solutions, Tirana, Albania \\
  Faculty of Natural Sciences \\
  University of Tirana \\
  {\small ORCID: 0009-0002-5477-3511} \\
  \texttt{edyrkaj@gmail.com} \\\And
  Freda Dyrkaj \\
  Aleksandër Moisiu University of Durrës \\
  Faculty of Natural Sciences \\
  University of Tirana \\
  {\small ORCID: 0009-0004-4181-1958} \\
  \texttt{fredadyrkaj@gmail.com}}

\begin{document}
\maketitle

\begin{abstract}
Albanian speakers routinely type without the diacritic letters \ex{ë} and \ex{ç}.
Most of the resulting errors can be repaired with a dictionary, but several of the
most frequent words in the language exist in both forms (\ex{ne}/\ex{në},
\ex{te}/\ex{të}, \ex{se}/\ex{së}, \ex{me}/\ex{më}), so the correct spelling depends on
the sentence. We present \sys{}, an Albanian writing assistant for mobile keyboards and
online services, built around a precision-first hybrid pipeline. A deterministic layer,
derived from a Hunspell dictionary and corpus frequencies, applies 2{,}819 safe
context-free corrections and generates diacritic-insensitive spelling candidates. A
causal language model decides only the context-dependent cases, and only when one
reading wins by a fixed log-probability margin. We adapt Qwen3-1.7B to Albanian by LoRA
continued pre-training on 23.3M words of Wikipedia text. We release the lexical
resources (a 32.6k-word frequency lexicon, the correction table, a 125k-headword
dictionary and thesaurus, and a 2.6\,MB on-device n-gram model) together with
evaluation sets for diacritic restoration, ambiguous-twin disambiguation and next-word
prediction at \url{https://github.com/ESOFTSOLUTIONS/tastiera-research}. A lightweight offline baseline already restores ambiguous twins with 0.95
precision while changing only 0.5\% of correct words. Adapting the language model lowers
its bits per character from 1.70 to 1.20 and raises top-3 next-word accuracy from 0.31 to
0.42, but improves correction only once the twins of a sentence are decided jointly:
judged one at a time next to other stripped twins, the adapted model restores fewer of
them than the base model. With joint decisions it is the best system for diacritic
restoration ($F_{0.5}$ 0.905) and decides 87\% of ambiguous twins correctly, against
69\% for the offline rule.
\end{abstract}

\section{Introduction}
\label{sec:intro}

Albanian is written in a Latin alphabet of 36 letters, two of which carry diacritics:
\ex{ë}, the most frequent vowel of the language, and \ex{ç}. Phone and desktop
keyboards rarely place them within easy reach, and much everyday Albanian text is
written with \ex{e} and \ex{c} instead. In 11{,}874 public social-media comments
\citep{nurce2021shaj}, 94.5\% of the occurrences of words that require \ex{ë} or \ex{ç}
are typed without them (e.g.\ \ex{eshte} for \ex{është}), against 2.3\% in our
Wikipedia sentences.\footnote{Counted over the 2{,}819 pairs of our correction table
(\S\ref{sec:resources}), whose plain forms are not valid words.} The text stays
readable for a native speaker, but it is orthographically wrong, it hurts search and
downstream language processing, and it is unacceptable in formal writing.

Restoring the diacritics looks like a dictionary lookup, and most of the time it is:
\ex{eshte} is not an Albanian word, so it must be \ex{është}. The hard cases are the
\emph{ambiguous twins}, pairs in which both spellings are valid and frequent words:
\ex{ne} (``we'') and \ex{në} (``in''), \ex{te} (``at'') and \ex{të} (a particle), \ex{se}
(``that'') and \ex{së} (a genitive marker), \ex{me} (``with'') and \ex{më} (``me,
more''). These are among the most frequent tokens in Albanian text, so even a small
error rate on them is visible in almost every sentence, and only the context can decide.

A keyboard adds a further constraint: a wrong automatic change is much more costly than
a missed one, because the user has to notice and undo it. The system must therefore be
\emph{precise} first and complete second, and it must run with keyboard latency,
largely on the device.

This paper describes \sys{}, an Albanian writing assistant that addresses these
constraints with a hybrid design. Our contributions are:
\begin{enumerate}
  \item \textbf{Resources.} An Albanian frequency lexicon (32{,}592 words), a table of
  2{,}819 safe context-free corrections, a 124{,}846-entry dictionary and thesaurus, a
  compact on-device n-gram model, and a cleaned 23.3M-word training corpus, all built
  by open scripts from openly licensed sources (\S\ref{sec:resources}).
  \item \textbf{A precision-first hybrid pipeline} that separates deterministic
  corrections from context-dependent ones and lets a language model decide the latter
  only with a margin (\S\ref{sec:method}).
  \item \textbf{A language model adapted to Albanian} by LoRA continued pre-training of
  Qwen3-1.7B, and a measurement of what this adaptation buys inside the pipeline
  (\S\ref{sec:lm}).
  \item \textbf{An evaluation} with three test sets, six systems ranging from no change
  to the adapted model, and metrics that put the false-positive rate on correct words
  next to precision and recall (\S\ref{sec:experiments}, \S\ref{sec:results}).
\end{enumerate}

\section{Related Work}
\label{sec:related}

\paragraph{Diacritic restoration.}
Most work treats restoration as character-level sequence labelling on fully stripped
text and reports word accuracy. \citet{naplava2018diacritics} combine a bidirectional
recurrent network with an n-gram language model in beam search and release a dataset of
twelve languages built from Wikipedia and web text; Albanian is not among them.
\citet{csanady2022dilated} come close to that accuracy with a 10\,MB dilated
convolutional model that runs in a web browser, evaluated on Czech, Hungarian, Polish
and Slovak. In their manual analysis of 500 Hungarian errors, almost half (47\%) involve
inputs with several valid restorations and about a fifth (19\%) stem from errors in the
reference corpus, two effects we also observe (\S\ref{sec:results}). \citet{laki2020diacritic} cast
restoration as translation with a transformer and cover 14 languages, including Albanian:
trained on 1.45M OpenSubtitles segments, their monolingual model reaches a word-level
F1 of 93.3\% and an accuracy of 95.3\% on Albanian, among the lowest of the 14
languages. All three settings remove every diacritic from the input and score every
word, whereas our test sets strip diacritics only partially (T1) or only from twins
(T2), and we report precision and the false-positive rate on correct words, since a
keyboard must not damage what the user typed correctly. The numbers are therefore not
directly comparable. We also treat restoration as one part of a correction pipeline, in
which unambiguous cases are solved deterministically and a language model is consulted
only for genuinely ambiguous ones.

\paragraph{Albanian spelling correction.}
\citet{trandafili2022seq2seq} train a sequence-to-sequence model with attention to
detect and correct misspellings, on a corpus of 958{,}116 sentences from e-books,
Wikipedia and legal texts, and \citet{mati2021spellcheck} build an Albanian
spell-checking dictionary by comparing word usage across a 49k-sentence corpus from
several domains. We could not obtain the full text of either paper, so these
descriptions follow their abstracts, which do not say whether missing \ex{ë}/\ex{ç} or
ambiguous pairs such as \ex{ne}/\ex{në} are handled separately. We found no public
release of either dataset, so we cannot evaluate on them; our lexicon instead starts
from an openly licensed Hunspell dictionary \citep{korrektor} and subtitle frequencies,
and all of our resources are released.

\paragraph{Noisy-channel and candidate-based correction.}
Classical spelling correction generates candidates within a small edit distance and
ranks them with an error model and a language model \citep{brill2000improved}. Our
candidate generator follows the symmetric-delete idea \citep{symspell} but works on
diacritic-folded forms, so that \ex{ë}/\ex{e} and \ex{ç}/\ex{c} cost nothing.

\paragraph{Language models for Albanian.}
Albanian is a mid-resource language in multilingual pre-training: CC-100, the training
corpus of XLM-R, contains 918M Albanian tokens \citep{conneau2020xlmr}, and Qwen3 lists
Albanian among the 119 languages and dialects it supports \citep{qwen3}. HPLT~3.0
releases web-scale Albanian data and monolingual models; on the Albanian minimal pairs
of MultiBLiMP \citep{jumelet2025multiblimp} its masked language model reaches 97.9\%
against 93.8\% for XLM-R, and it skips Albanian for tagging and parsing because
Universal Dependencies has no Albanian treebank large enough for fine-tuning
\citep{oepen2025hplt3}. Our twin test is a minimal-pair task of the same kind
(\ex{ne}/\ex{në}), embedded in a correction pipeline. Tokenizers trained mostly on other
languages split some languages into many more tokens than others
\citep{petrov2023tokenizers}, which raises cost and latency; the Qwen3 tokenizer uses
2.5 tokens per Albanian word on our validation text (\S\ref{sec:lm}).

\section{Albanian Orthography and the Task}
\label{sec:task}

Let $\phi$ be the \emph{fold} that maps \ex{ë}$\to$\ex{e} and \ex{ç}$\to$\ex{c} (and
the upper-case forms likewise). Typing without diacritics replaces a word $w$ by
$\phi(w)$, or, when the user types some diacritics, by a form between the two. We
distinguish three error classes (Table~\ref{tab:errors}).

\begin{table}[t]
\centering\small
\begin{tabular}{@{}lll@{}}
\toprule
Class & Example & Needs \\
\midrule
Unambiguous diacritic & \ex{eshte}$\to$\ex{është} & lexicon \\
Ambiguous twin & \ex{ne}$\to$\ex{në} (or not) & context \\
Other misspelling & \ex{Shqiperia}$\to$\ex{Shqipëria} & candidates \\
\bottomrule
\end{tabular}
\caption{Error classes addressed by \sys{}.}
\label{tab:errors}
\end{table}

\paragraph{Ambiguous twins.} We call $(w, w')$ a twin pair when $\phi(w)=\phi(w')$, both
are valid words, and both are frequent. The pipeline treats the pairs \ex{ne/në},
\ex{te/të}, \ex{se/së}, \ex{me/më} and \ex{ca/ça} as twins. In the reference sentences of our T1 test set, which are sampled without regard to
twins, 14.6\% of all word tokens belong to a twin pair.

\paragraph{Task definition.} Given a sentence typed with possibly missing diacritics and
other misspellings, the system returns a set of word replacements, each with a
confidence. A keyboard applies high-confidence replacements automatically
(\emph{auto} mode) and shows the rest as suggestions (\emph{all} mode, if the user
accepts every suggestion). Separately, given a left context, the system predicts the
next word or completes the word being typed.

\section{Resources}
\label{sec:resources}

All resources are produced by open scripts from openly licensed sources
(Table~\ref{tab:sources}). Two signals are combined throughout: a normative
dictionary decides \emph{whether} a word is correct, and corpus counts decide
\emph{how common} it is.

\begin{table}[t]
\centering\small
\begin{tabular}{@{}p{3.2cm}p{1.6cm}p{2.0cm}@{}}
\toprule
Source & Licence & Role \\
\midrule
Hunspell \texttt{sq\_AL} \citep{korrektor} & GPL-3.0 & validity, $\sim$1.3M forms \\
OpenSubtitles frequencies \citep{frequencywords} & CC BY-SA 4.0 & word frequency \\
Albanian Wikipedia (2023-11-01) & CC BY-SA 4.0 & n-grams, LM corpus \\
Wiktionary (via kaikki.org) & CC BY-SA 4.0 & glosses, inflection \\
AlbaNet (Open Multilingual Wordnet) & GPL-3.0 / CC BY 3.0 & definitions, synsets \\
\bottomrule
\end{tabular}
\caption{Sources. Derived resources inherit their terms.}
\label{tab:sources}
\end{table}

\paragraph{Lexicon.} We take every alphabetic word with a count of at least 3 from a
50k-word frequency list derived from OpenSubtitles, and keep it if Hunspell accepts it.
Subtitles are a large source of everyday written Albanian, but they contain many
diacritic-less misspellings; the dictionary filter removes them. The result has
\textbf{32{,}592} valid words with frequencies.

\paragraph{Safe correction table.} We group the frequency-list words by their fold. In
each group, let $b$ be the most frequent valid member. Every other member $w$ becomes a
rule $w\to b$ if (i) $w$ is not one of 13 protected short words (the twins and single
letters), (ii) $b$ has more diacritics than $w$, so that diacritics are only ever added,
never removed, and (iii) $w$ is invalid, or $f(b)/f(w) \ge 5$. Condition (iii) is what
keeps \ex{ne}$\to$\ex{në} out of the table: \ex{në} is only about four times as frequent
as \ex{ne}. The table has \textbf{2{,}819} rules (\ex{eshte}$\to$\ex{është},
\ex{qe}$\to$\ex{që}, \ex{nje}$\to$\ex{një}, \ex{per}$\to$\ex{për}, \ldots).

\paragraph{On-device n-gram model.} From Wikipedia prose we count word bigrams
(including a sentence-start symbol) and trigrams. Words outside the lexicon break the
chain, so no n-gram spans a name, a number or a misspelling, and the model can never
suggest a misspelled word. We keep the 8 most frequent followers of each word (count
$\ge 3$) and, for two-word contexts seen at least 40 times, the 5 most frequent
followers (count $\ge 4$). The resulting 60{,}161 context lines (2.6\,MB) are sorted by
bytes and binary-searched from a memory-mapped file, which fits the memory limit of an
iOS keyboard extension. Paragraphs of the held-out split (\S\ref{sec:lm}) are excluded.

\paragraph{Dictionary and thesaurus.} Fjalori merges every Hunspell lemma (124{,}846
headwords) with Albanian definitions and synonym sets from AlbaNet ($\sim$5.9k and
$\sim$8.4k words), English glosses, inflection tables, pronunciation and etymology from
Wiktionary ($\sim$13.5k words), and $\sim$9.7k inflected forms that redirect to their
lemma. It is a product feature rather than part of the correction pipeline, and is
is released with the other resources.

\paragraph{LM corpus.} \texttt{sq-corpus} keeps Wikipedia paragraphs of at least 120
characters that contain at least one \ex{ë} or \ex{ç} (a cheap signal of correctly
written Albanian), drops markup-like lines and exact duplicates, and holds out 1\% at
random: 328{,}443 training paragraphs (23.3M words) and 3{,}317 validation paragraphs
(0.24M words). All test sets are built from the validation split only.

\section{Method}
\label{sec:method}

\subsection{Correction pipeline}

Let $s=w_1\ldots w_n$ be the words of a sentence, $A$ the correction table, $V$ the
validity test (lexicon or Hunspell), $T$ the twin pairs, and $\log P(s)$ the total
log-probability of $s$ under a causal language model.

\paragraph{Per-word decision.} For each word $w_i$:
\begin{enumerate}
  \item If $w_i\in A$, replace it by $A(w_i)$ with confidence 0.97.
  \item If $w_i$ has a twin $w'$, let $s'$ be $s$ with $w_i$ replaced by $w'$ and
  $\Delta=\log P(s')-\log P(s)$. Replace only if $\Delta\ge\tau$ (we use
  $\tau=2$ nats), with confidence $\min(0.99,\,0.80+\Delta/40)$.
  \item If $V(w_i)$, keep it.
  \item Otherwise generate candidates $C(w_i)$ (below). If $|C|>1$, score each
  sentence variant with the language model and take the best (confidence 0.90 if it
  wins by $\tau$, otherwise 0.75). Without the model, take the most frequent candidate
  (confidence 0.95 if it differs only in diacritics, otherwise 0.85).
\end{enumerate}
Case is preserved. A capitalised word that is not sentence-initial is treated as a
likely proper noun, and only its diacritics may be restored.

\paragraph{Two passes.} A first pass applies every decision with confidence at least
0.95 that needs no context. The second pass makes the context-dependent decisions on the
\emph{cleaned} sentence, so that the model compares \ex{ne shkollë} with \ex{në shkollë}
rather than with \ex{në shkolle}. The keyboard auto-applies replacements with
confidence $\ge 0.95$ and offers the others as suggestions.

\paragraph{Joint twin decisions.} Step~2 judges each twin with the other twins of the
sentence as typed, so on input without diacritics every twin is judged next to other
stripped twins. We therefore also decide the twins of a sentence together. For the $k$
twins of $s$ we score, in one batch, all $2^k$ sentences obtained by replacing or keeping
each of them, and let $\hat{s}$ be the most probable. Twin $i$ is replaced if $\hat{s}$
replaces it and
\[
\Delta_i=\log P(\hat{s})-\max_{s'':\ w_i\ \text{kept}}\log P(s'')\ \ge\ \tau,
\]
with the confidence of step~2. Sentences with more than five twins are processed in
groups of five from left to right, with the decisions of earlier groups applied. With a
single twin this is exactly step~2. We call step~2 \emph{independent} and this variant
\emph{joint}; spelling decisions (step~4) are the same in both.

\paragraph{Candidate generation.} We index every lexicon word $v$ under $\phi(v)$ and
under each single-character deletion of $\phi(v)$. Candidates for $w$ are the words
sharing a key with $\phi(w)$ or one of its single deletions, a symmetric-delete scheme
\citep{symspell} on folded forms. It covers missing diacritics at no cost plus one
insertion, deletion or substitution, but not transpositions. Candidates with the same
fold come first, then by frequency. When no candidate has the same fold (inflected forms
and names missing from the 32k lexicon), we enumerate the $2^k-1$ ways of restoring
diacritics at the $k\le6$ eligible positions and keep those Hunspell accepts.

\subsection{Word prediction and completion}

\paragraph{Completion.} For a partially typed word, we take up to 25 lexicon words with
that prefix, matched without regard to diacritics the user did not type, and rank them
by the language model's score of the prompt followed by the word.

\paragraph{Next word.} One forward pass over the prompt gives the next-token
distribution. We keep the 12 most probable tokens that start a new word and extend all
of them in one batch by greedy decoding until the first non-letter character, scoring
each word by the sum of its token log-probabilities. Words outside the lexicon are
discarded, so the model cannot propose invented or misspelled words.

\paragraph{On device.} The keyboard predicts from trigram followers, then bigram
followers. It also has an offline twin rule: it replaces $w$ by its twin $w'$ after the
previous word $p$ if $c(p,w')\ge20$ and $c(p,w')\ge5\max(c(p,w),1)$, and never at the
start of a sentence (\ex{Ne jemi} = ``We are'').

\subsection{Language model adaptation}
\label{sec:lm}

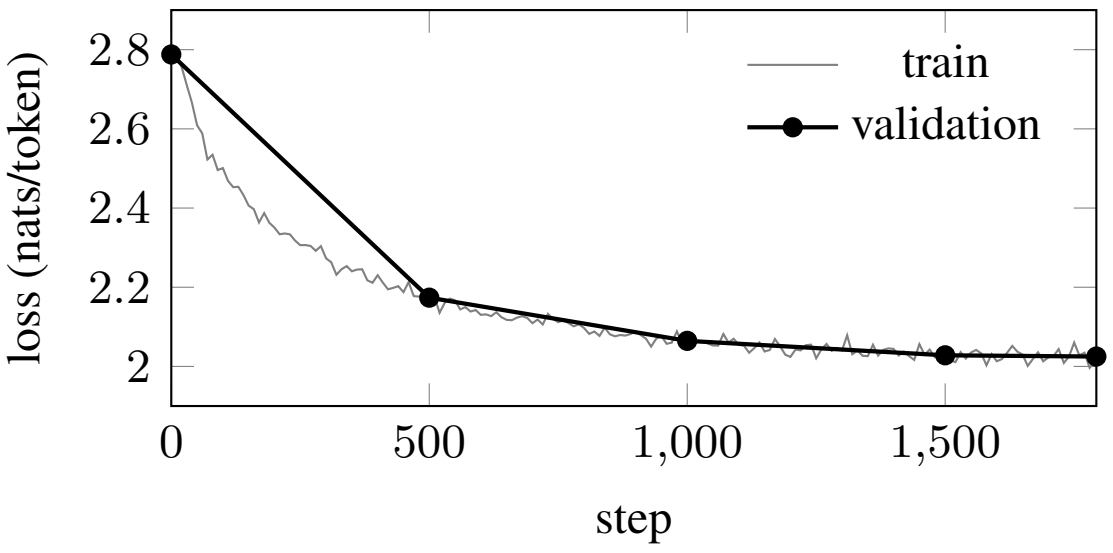
\begin{figure}[t]
\centering
\begin{tikzpicture}
\begin{axis}[
  width=\columnwidth, height=4.2cm,
  xlabel={step}, ylabel={loss (nats/token)},
  xmin=0, xmax=1793, ymin=1.9, ymax=2.9,
  legend style={font=\footnotesize, draw=none, fill=none}, legend pos=north east,
  tick label style={font=\footnotesize}, label style={font=\footnotesize},
]
\addplot[gray, thin] table[x=step, y=loss] {figures/train_loss.dat};
\addlegendentry{train}
\addplot[black, thick, mark=*, mark size=1.5pt] table[x=step, y=loss] {figures/eval_loss.dat};
\addlegendentry{validation}
\end{axis}
\end{tikzpicture}
\caption{LoRA continued pre-training of Qwen3-1.7B-Base on \texttt{sq-corpus}. Step 0 is
the base model.}
\label{fig:training}
\end{figure}

The server uses Qwen3-1.7B-Base \citep{qwen3}, a multilingual causal model whose
tokenizer splits Albanian into about 2.5 tokens per word. We adapt it by continued
pre-training on \texttt{sq-corpus} with LoRA \citep{hu2021lora} (rank 16, $\alpha=32$,
dropout 0.05) on all attention and feed-forward projections, packing documents into
1{,}024-token blocks, for one epoch with learning rate $2\cdot10^{-4}$, a cosine schedule
and 3\% warm-up. The adapter is merged into the base weights, so the service loads an
ordinary model. LoRA trains 17.4M parameters (1.0\% of 1.74B). Training uses one NVIDIA
A100 (80\,GB) in bfloat16 with 32 blocks per step (batch 4, 8 accumulation steps): 1{,}793
steps over 58.9M tokens, in 2.2 hours. Validation loss falls from 2.79 to 2.03 nats per
token, i.e.\ from 1.63 to 1.18 bits per character on the held-out blocks, with most of the
gain in the first 500 steps (Figure~\ref{fig:training}).

\section{Experimental Setup}
\label{sec:experiments}

\paragraph{Test sets.} From the held-out Wikipedia paragraphs we extract sentences of
6--40 words and build three disjoint sets of 1{,}000 items each:
\textbf{T1 Diacritics}: every word containing \ex{ë}/\ex{ç} loses them with probability
0.6 (4{,}760 errors among 20{,}438 words);
\textbf{T2 Twins}: only \ex{në, të, së, më, ça} are replaced by their plain twin, and
plain twins that were already correct stay as they are, which tests false positives
(2{,}939 errors, 3{,}403 twin tokens);
\textbf{T5 Prediction}: a context and the following word (at a random position $\ge3$).

\paragraph{Systems.} \textsc{Identity} (no change);
\textsc{Table} (the correction table only);
\textsc{Device} (table plus the offline n-gram twin rule, i.e.\ the keyboard without a
network);
\textsc{Lexicon} (the full pipeline without a language model);
\textsc{LM-base} and \textsc{LM-sq} (the pipeline with Qwen3-1.7B-Base and with our
adapted model), each with independent and joint twin decisions
(\S\ref{sec:method}). Pipeline systems are reported in \emph{auto} mode (confidence $\ge0.95$)
and in \emph{all} mode (every suggestion accepted).

\paragraph{Metrics.} Following grammatical error correction practice
\citep{dahlmeier2012better}, we count a true positive when a changed word equals the
reference, and report precision, recall and $F_{0.5}$, which weights precision twice as
much as recall. We also report the \textbf{false-positive rate}: the share of words that
were already correct and were changed. For prediction we report top-1 and top-3
next-word accuracy, top-3 completion accuracy after two typed letters, and the keystroke
savings rate with a three-word suggestion bar. For the language models we report bits per
character on held-out text, which does not depend on the tokenizer. Language-model metrics are computed on an NVIDIA L4 GPU; latency
is the median time per request on an Apple M4 Pro (Mac mini, 24\,GB, MPS, fp32), measured
on 200 items per set.

\section{Results}
\label{sec:results}

\begin{table*}[t]
\centering\small
\begin{tabular}{@{}l rrrr r rrrr r@{}}
\toprule
& \multicolumn{5}{c}{T1 Diacritics} & \multicolumn{5}{c}{T2 Twins} \\
\cmidrule(lr){2-6}\cmidrule(lr){7-11}
System & P & R & $F_{0.5}$ & FPR\,\% & Sent. & P & R & $F_{0.5}$ & FPR\,\% & Twin acc. \\
\midrule
\textsc{Identity}      & -- & 0.000 & -- & 0.00 & 0.000 & -- & 0.000 & -- & 0.00 & 0.136 \\
\textsc{Table}         & 0.958 & 0.435 & 0.772 & 0.49 & 0.095 & 0.000 & 0.000 & -- & 0.36 & 0.136 \\
\textsc{Device}        & 0.961 & 0.606 & 0.860 & 0.65 & 0.190 & 0.953 & 0.652 & \textbf{0.873} & 0.52 & 0.691 \\
\textsc{Lexicon} auto  & 0.953 & 0.568 & 0.839 & 0.63 & 0.162 & 0.000 & 0.000 & -- & 0.58 & 0.136 \\
\textsc{Lexicon} all   & 0.877 & 0.591 & 0.799 & 2.18 & 0.138 & 0.000 & 0.000 & -- & 1.82 & 0.136 \\
\midrule
\multicolumn{11}{@{}l}{\emph{Independent twin decisions}} \\
\textsc{LM-base} auto  & 0.951 & 0.649 & 0.870 & 0.80 & 0.242 & 0.827 & 0.197 & 0.504 & 0.66 & 0.302 \\
\textsc{LM-base} all   & 0.897 & 0.815 & 0.879 & 2.50 & 0.373 & 0.819 & 0.570 & 0.753 & 2.03 & 0.617 \\
\textsc{LM-sq} auto    & 0.956 & 0.633 & 0.867 & 0.68 & 0.265 & 0.746 & 0.105 & 0.335 & 0.57 & 0.227 \\
\textsc{LM-sq} all     & 0.900 & 0.798 & 0.878 & 2.34 & 0.391 & 0.780 & 0.421 & 0.666 & 1.91 & 0.495 \\
\midrule
\multicolumn{11}{@{}l}{\emph{Joint twin decisions}} \\
\textsc{LM-base} auto  & 0.955 & 0.703 & 0.891 & 0.79 & 0.271 & 0.893 & 0.359 & 0.688 & 0.70 & 0.440 \\
\textsc{LM-base} all   & 0.901 & 0.877 & 0.896 & 2.57 & 0.455 & 0.866 & 0.826 & 0.858 & 2.06 & 0.837 \\
\textsc{LM-sq} auto    & 0.960 & 0.737 & \textbf{0.905} & 0.73 & 0.327 & 0.916 & 0.421 & 0.742 & 0.62 & 0.498 \\
\textsc{LM-sq} all     & 0.907 & 0.897 & \textbf{0.905} & 2.46 & \textbf{0.505} & 0.876 & 0.859 & \textbf{0.873} & 1.96 & \textbf{0.871} \\
\bottomrule
\end{tabular}
\caption{Correction results on 1{,}000 sentences per set. FPR: share of already-correct
words that were changed. Sent.: sentences fully correct. Twin acc.: accuracy on the
tokens \ex{ne, te, se, me, ca} of the input. \emph{Independent}: each twin is judged
with the other twins as typed; \emph{joint}: the twins of a sentence are decided
together (\S\ref{sec:method}).}
\label{tab:correction}
\end{table*}

\begin{table}[t]
\centering\small
\begin{tabular}{@{}lrrrr@{}}
\toprule
System & Top-1 & Top-3 & Compl.@2 & KSR \\
\midrule
\textsc{N-gram} (device) & 0.207 & 0.288 & 0.283 & 0.331 \\
\textsc{LM-base}         & 0.200 & 0.312 & 0.288 & 0.392 \\
\textsc{LM-sq}           & 0.304 & 0.423 & 0.359 & 0.480 \\
\bottomrule
\end{tabular}
\caption{Next-word prediction on T5 (1{,}000 items; 83\% of targets are in the
lexicon). Compl.@2: top-3 completion after two letters. KSR: keystroke savings rate.}
\label{tab:prediction}
\end{table}

\paragraph{Deterministic layer.} The correction table alone repairs 43\% of the missing
diacritics in T1 at a precision of 0.96, and the full lexicon pipeline raises recall to
57\% at the same precision. Accepting every suggestion (\emph{all} mode) adds little
recall but more than triples the false-positive rate, which supports applying only
high-confidence replacements automatically. As designed, neither system touches the
twins (T2).

\paragraph{The offline twin rule is a strong baseline.} The keyboard's n-gram rule
restores 65\% of the stripped twins with a precision of 0.95, while changing 0.5\% of
correct words. It needs no network and adds no measurable latency. Rebuilding the
n-grams with the evaluation paragraphs excluded changed top-3 prediction accuracy from
0.297 to 0.288 and left twin $F_{0.5}$ unchanged, so the result is not an artefact of
overlap between the n-gram source and the test data.

\paragraph{Language models.} Adding the unadapted base model makes the pipeline the
best system on T1: in auto mode recall rises from 0.568 to 0.649 at the same precision
(0.951), and $F_{0.5}$ from 0.839 to 0.870, while the false-positive rate grows from
0.63\% to 0.80\%. Accepting every suggestion raises recall to 0.815 but changes 2.5\% of
correct words. With independent twin decisions, the base model is clearly behind the
offline n-gram rule on the twins:
auto mode restores only 20\% of the stripped twins at a precision of 0.83, and even
\emph{all} mode reaches 57\% at 0.82, against 65\% at 0.95 for \textsc{Device}. The
auto-mode confidence mapping makes the model conservative here (confidence 0.95 is
reached only at a margin $\Delta\ge6$ nats), see the $\tau$ ablation. For prediction,
the base model improves top-3 accuracy over the n-grams (0.312 vs.\ 0.288) and the
keystroke savings rate (0.392 vs.\ 0.331), with a slightly lower top-1 (0.200 vs.\
0.207). On held-out paragraphs it reaches 1.70 bits per character, with 2.51 tokens per
Albanian word. The language model dominates the cost: on the M4 Pro the deterministic
layer needs 2\,ms per sentence, the pipeline with the model 232\,ms on T1 and 458\,ms on
T2, where every twin needs a pair of scores, and a next-word request 530\,ms. The adapted
model has the same latency, since only its weights change. 

\paragraph{With independent decisions, adaptation helps prediction, not correction.} Continued pre-training makes
the model a much better model of Albanian: bits per character on held-out paragraphs
fall from 1.70 to 1.20, and next-word prediction improves on every measure (top-1 0.200
to 0.304, top-3 0.312 to 0.423, completion after two letters 0.288 to 0.359, keystroke
savings 0.392 to 0.480). Correction does not improve. On T1 the adapted model is
slightly more precise (0.956 vs.\ 0.951, false-positive rate 0.68\% vs.\ 0.80\%) but
restores fewer diacritics (recall 0.633 vs.\ 0.649), so $F_{0.5}$ is unchanged (0.867
vs.\ 0.870). On the twins it is worse: auto-mode recall halves (0.197 to 0.105) and
\emph{all}-mode recall falls from 0.570 to 0.421 at lower precision. Lower perplexity
therefore does not translate into better twin decisions when each twin is judged on its
own; the next paragraphs show why.

\begin{table*}[t]
\centering\small
\begin{tabular}{@{}r rr rr rr rr@{}}
\toprule
& \multicolumn{4}{c}{Pipeline context} & \multicolumn{4}{c}{Oracle context} \\
\cmidrule(lr){2-5}\cmidrule(lr){6-9}
& \multicolumn{2}{c}{\textsc{LM-base}} & \multicolumn{2}{c}{\textsc{LM-sq}}
& \multicolumn{2}{c}{\textsc{LM-base}} & \multicolumn{2}{c}{\textsc{LM-sq}} \\
$\tau$ & R & FPR\,\% & R & FPR\,\% & R & FPR\,\% & R & FPR\,\% \\
\midrule
0 & 0.770 & 12.5 & 0.660 & 5.2 & 0.977 & 12.1 & 0.990 & 6.9 \\
1 & 0.674 & 10.6 & 0.536 & 4.1 & 0.954 & 10.6 & 0.982 & 6.3 \\
2 & 0.570 & 8.2 & 0.421 & 3.4 & 0.914 & 9.3 & 0.967 & 5.2 \\
4 & 0.340 & 5.6 & 0.230 & 0.9 & 0.721 & 6.5 & 0.856 & 2.8 \\
6 & 0.195 & 3.4 & 0.103 & 0.0 & 0.445 & 4.7 & 0.553 & 0.6 \\
\bottomrule
\end{tabular}
\caption{Twin decisions on T2 as a function of the margin $\tau$ (3{,}403 twin tokens,
2{,}939 of which need the diacritic). A twin is changed when its margin $\Delta\ge\tau$;
auto mode corresponds to $\Delta\ge6$. R: share of stripped twins restored; FPR: share of
the 464 correct plain twins that were changed. \emph{Pipeline}: the context the system
sees, with the other twins still stripped; \emph{oracle}: every other word as in the
reference.}
\label{tab:tau}
\end{table*}

\paragraph{Why adaptation does not help independent twin decisions.} To separate the decision rule from
the model, we record the margin $\Delta$ of every twin token once and evaluate any
threshold offline (Table~\ref{tab:tau}); at $\tau=2$ this reproduces the twin counts of
Table~\ref{tab:correction} exactly. Two findings stand out. First, the margin is not the
main problem: lowering $\tau$ from 2 to 0 raises the adapted model's recall on T2 from
0.42 to 0.66, but it remains below the base model at every $\tau$. Second, the context
is: when every other word is correct, both models decide almost every twin correctly
(choosing the more probable spelling is right for 96.4\% of twin tokens with the base
model and 98.2\% with the adapted one), and the adapted model is the better judge, with
higher recall and half the false-positive rate. In the context the pipeline actually
sees, where the neighbouring twins are still stripped, accuracy drops to 78.4\% for the
base model and to 69.9\% for the adapted one. Adaptation therefore makes the model
better at the decision but more sensitive to the noise around it; one possible
explanation, which we have not tested, is that a model trained only on correctly
written text reads a diacritic-free context as evidence for diacritic-free spellings.
The auto-mode cut-off ($\Delta\ge6$) is a further, deliberate cost: it keeps the
false-positive rate on twins at or below 3.4\% but restores at most a fifth of them.
Both findings point to deciding the twins jointly. Finally, the twin decisions on T2 are themselves precise (twin-level
precision 0.98 for the base and 0.99 for the adapted model at $\tau=2$); almost all of the false positives behind the
\emph{all}-mode precision on T2 in Table~\ref{tab:correction} (332 of 370 and of 348)
come from ordinary spelling suggestions on non-twin words.

\paragraph{Joint twin decisions.} Deciding the twins of a sentence together closes most
of the gap and reverses the ranking of the two models (Table~\ref{tab:correction}, lower
block). With the adapted model, auto-mode $F_{0.5}$ on T2 rises from 0.335 to 0.742 and
\emph{all}-mode twin accuracy from 0.495 to 0.871; with the base model the gains are
smaller (0.504 to 0.688, and 0.617 to 0.837). T1 benefits as well, since its sentences
also contain stripped twins: the adapted model's auto-mode $F_{0.5}$ rises from 0.867 to
0.905, with recall 0.737 at precision 0.960, and in \emph{all} mode it decides 93\% of
the twin tokens correctly (71\% with independent decisions). With joint decisions the
adapted model is better than the base model on every correction measure in the table, at a
lower false-positive rate (0.73\% vs.\ 0.79\% on T1 and 0.62\% vs.\ 0.70\% on T2 in auto
mode), which matches its better judgement in clean context (Table~\ref{tab:tau}). Joint
decisions do not change any non-twin decision, so the 332 non-twin false positives on T2
are unchanged, and twin-level precision in \emph{all} mode is 0.99 for the adapted and
0.98 for the base model. Compared with the offline rule, \textsc{LM-sq} with joint
decisions is now the best system on T1 (auto $F_{0.5}$ 0.905 vs.\ 0.860, at a
false-positive rate of 0.73\% vs.\ 0.65\%). On T2 in \emph{all} mode it matches
\textsc{Device} in $F_{0.5}$ (0.873) and restores far more twins (recall 0.859 vs.\
0.652, twin accuracy 0.871 vs.\ 0.691), at lower precision, almost all of it lost to
non-twin spelling suggestions. In auto mode the confidence cut-off ($\Delta\ge6$) still
keeps twin recall at 0.42, below the offline rule; a separate, lower cut-off for twins
would need to be tuned on held-out data, which we leave to future work. Joint decisions
change the latency profile rather than the typical cost: on the M4 Pro the median is
181\,ms on T1 (232\,ms independent, since all twins share one batch) and 467\,ms on T2
(458\,ms), but the 95th percentile rises from 0.9 to 2.4\,s on T1 and from 1.3 to 2.8\,s
on T2, because a group of five twins needs 32 sentence scores.

\paragraph{False positives and noisy references.} Part of what we count as false
positives are corrections of errors present in the Wikipedia reference text itself
(e.g.\ \ex{here} for \ex{herë}). We inspected by hand all 99 changes that the
\textsc{Lexicon} system makes to reference-identical words on T1 in auto mode. In 56 of
them the reference itself is non-standard (\ex{nje}, \ex{eshte}, \ex{per}, \ex{qënë},
\ldots) and the system's output is the standard form; 39 change a valid word; 4 are
unclear (dialect quotations, non-standard words where the suggestion is also wrong). If
the 56 were counted as correct, precision would rise from 0.953 to 0.973 and the
false-positive rate would fall from 0.63\% to 0.27\%. Of the 39 genuine errors, 37 come
from the correction table. By type, 21 turn the oblique indefinite form of a feminine noun in
\ex{-ë} into the nominative (\ex{kësaj kohe}, \ex{një klase} $\to$ \ex{kohë},
\ex{klasë}), 13 add a diacritic to a foreign word or proper name (\ex{Hall of Fame}
$\to$ \ex{Famë}), and 4 confuse a verb with its twin (\ex{qe} `was' $\to$ \ex{që},
\ex{të ketë} $\to$ \ex{këtë}). The frequency-ratio condition of the table thus admits
valid inflected forms, which context-aware decisions or an inflection-aware exception
list could filter; the labelled list is released with the evaluation.

\begin{table}[t]
\centering\small
\resizebox{\columnwidth}{!}{%
\begin{tabular}{@{}l rrr rrr@{}}
\toprule
& \multicolumn{3}{c}{auto} & \multicolumn{3}{c}{all} \\
\cmidrule(lr){2-4}\cmidrule(lr){5-7}
Variant & P & R & FPR\,\% & P & R & FPR\,\% \\
\midrule
\textsc{Lexicon} (full)        & 0.953 & 0.568 & 0.63 & 0.877 & 0.591 & 2.18 \\
\quad -- proper-noun rule      & 0.953 & 0.568 & 0.63 & 0.787 & 0.591 & 4.45 \\
\quad -- correction table      & 0.957 & 0.356 & 0.27 & 0.842 & 0.379 & 1.82 \\
\quad fold only                & 0.958 & 0.525 & 0.57 & 0.958 & 0.525 & 0.57 \\
\quad fold + edit dist.\ 1     & 0.958 & 0.525 & 0.57 & 0.843 & 0.525 & 2.05 \\
\bottomrule
\end{tabular}}
\caption{Ablations of the deterministic layer on T1 (no language model). \emph{fold
only}: candidates share the letters of the input ignoring \ex{ë}/\ex{ç};
\emph{+ edit dist.\ 1} adds edit-distance-1 neighbours; the full system also restores
\ex{ë}/\ex{ç} with Hunspell.}
\label{tab:ablation}
\end{table}

\paragraph{Ablations.} Table~\ref{tab:ablation} removes one component of the
deterministic layer at a time. The correction table contributes most: without it,
auto-mode recall falls from 0.568 to 0.356. Restoring \ex{ë}/\ex{ç} with Hunspell adds
4.3 points of recall (0.525 to 0.568) at a cost of 0.5 points of precision. Edit-distance
candidates add no recall on T1, whose only errors are missing diacritics, but in
\emph{all} mode they raise the false-positive rate from 0.57\% to 2.05\%. The
proper-noun rule does not change auto mode, but without it \emph{all}-mode precision
drops from 0.877 to 0.787 and the false-positive rate doubles to 4.45\%, because
capitalised words outside the lexicon then receive ordinary spelling candidates. On T2 none of the variants
restores a twin, and their false-positive rates differ in the same direction (0.31--3.79\%).
The language-model margin is ablated in Table~\ref{tab:tau}, and joint against
independent twin decisions in Table~\ref{tab:correction}. Applying the
deterministic fixes before the model decides (two passes) matters on T1, where other
words are also missing diacritics: choosing the more probable twin is right for 86.4\%
(base) and 85.2\% (adapted) of twin tokens with two passes, against 78.1\% and 67.4\% when
the model scores the raw input. On T2, where only twins are wrong, the two variants are
equal.

\section{Conclusion}
\label{sec:conclusion}

We presented \sys{}, a hybrid Albanian writing assistant in which a dictionary-derived
deterministic layer handles the bulk of missing diacritics and a language model is
consulted only for context-dependent decisions, under a precision-first margin rule. We
release the lexical resources, the evaluation sets and the scripts that build them.
Adapting Qwen3-1.7B to Albanian makes it a much better predictor of
the next word, and in a clean context a better judge between ambiguous twins (98\% of
twin tokens decided correctly), but it is more sensitive to the other stripped twins in
the sentence: judged one at a time, it restores fewer twins than the base model. Deciding
the twins of a sentence jointly removes this weakness. The adapted model then becomes the
best system for diacritic restoration and decides 87\% of the ambiguous twins in our
twin test set correctly, against 69\% for the offline n-gram rule, which remains the
more precise choice for automatic replacement without a network. Future work includes a
twin-specific auto-apply threshold tuned on held-out data, a test set of real
user-typed text annotated by two annotators, an out-of-domain test set, a comparison with
a prompted general-purpose LLM, a distilled on-device model, and dialectal (Gheg) input.

\section*{Limitations}

\paragraph{Synthetic, single-domain evaluation.} All current test sets are derived from
Wikipedia by removing diacritics at random. Real users omit diacritics in patterns that
are not uniform, make other errors at the same time, and write in registers (chat,
social media, dialect) that Wikipedia does not cover. The reported numbers should
therefore be read as an upper bound for clean, standard text; an evaluation on real
user-typed and out-of-domain text is left to future work.

\paragraph{No LLM baseline.} We do not compare against a prompted general-purpose large
language model, so we cannot say how far such a model, used without adaptation, would
close the gap to our pipeline.

\paragraph{Mixed registers.} Validity comes from a normative dictionary, frequencies
from film subtitles, and sequences from an encyclopaedia. Each choice biases the system
in a different direction.

\paragraph{Corpus selection.} The LM corpus keeps only paragraphs containing \ex{ë} or
\ex{ç}, which favours longer, carefully edited prose.

\paragraph{Standard Albanian only.} Gheg and other dialectal spellings are not modelled
and may be ``corrected'' towards the standard.

\section*{Ethics Statement}

The keyboard performs its corrections on the device by default; text reaches the server
only when the user explicitly enables full access, and server logs do not store request
text. All training and evaluation data are publicly available texts under open licences;
no personal data was used.

\section*{Conflict of Interest}

\sys{} is a commercial product of E-Soft Solutions, a company founded by the first
author. The lexical resources, the test sets and the evaluation code are released
openly at \url{https://github.com/ESOFTSOLUTIONS/tastiera-research}: the code under GPL-3.0, and each data resource under the licence of its sources
(GPL-3.0 for the Hunspell-derived lexicon, correction table and dictionary; CC BY-SA 4.0
for the Wikipedia-derived n-gram model and test sets). The implementation of the
correction pipeline and the adapted language model are part of the product and are not
released; the pipeline is specified in \S\ref{sec:method}.

\bibliography{refs}

\end{document}